\documentclass[11pt]{article}

\usepackage[preprint]{acl}

\usepackage{times}
\usepackage{latexsym}
\usepackage{graphicx}
\usepackage{xcolor}
\usepackage{colortbl}
\usepackage{pifont}
\usepackage{booktabs}
\usepackage{multirow}
\usepackage[table]{xcolor}
\usepackage{pifont}

\definecolor{BaseBlue}{RGB}{232,241,250}
\definecolor{AgentGreen}{RGB}{232,244,236}
\definecolor{OursOrange}{RGB}{253,240,225}
\definecolor{BaseBlueDark}{RGB}{55,105,155}
\definecolor{AgentGreenDark}{RGB}{55,125,85}
\definecolor{OursOrangeDark}{RGB}{185,105,45}
\newcommand{\yes}{\textcolor{green!50!black}{\ding{51}}}
\newcommand{\no}{\textcolor{red!75!black}{\ding{55}}}
\usepackage[T1]{fontenc}

\usepackage[utf8]{inputenc}

\usepackage{microtype}

\usepackage{inconsolata}

\usepackage{graphicx}

\title{PaperTrail: Learning to Conduct Scientific Inquiry through Evidence-Grounded Tool Use}

\author{
    \textbf{Xuan Dong}\textsuperscript{1,*},
    \textbf{Huanyang Zheng}\textsuperscript{1,*},
    \textbf{Tianhao Niu}\textsuperscript{1,*},
    \textbf{Zhe Han}\textsuperscript{1},
    \textbf{Yixuan Zhang}\textsuperscript{1}
    \\
    \textbf{Xinda Liu}\textsuperscript{2},
    \textbf{Lingtao Liang}\textsuperscript{1},
    \textbf{Qiguang Chen}\textsuperscript{1},
    \textbf{Qingfu Zhu}\textsuperscript{1,\ensuremath{\dagger}},
    \textbf{Wanxiang Che}\textsuperscript{1}
    \\
    \textsuperscript{1}Harbin Institute of Technology, Harbin, China
    \\
    \textsuperscript{2}Tongji University, Shanghai, China
    \\
    \texttt{\{xd,qfzhu,car\}@ir.hit.edu.cn}
}

\begin{document}
\maketitle

\begingroup
\renewcommand{\thefootnote}{\fnsymbol{footnote}}
\footnotetext[1]{
    Equal contribution.
    \quad
    $\dagger$ Corresponding author.
}
\endgroup

\begin{abstract}
Scientific research requires agents to retrieve literature, interpret multimodal content, and synthesize evidence across papers. However, we observe three main challenges in developing such agents: (1) the scarcity of high-quality multimodal tasks requiring cross-paper and cross-figure evidence integration, (2) the lack of reliable task verification and effective tool-use trajectories, and (3) the limited availability of capable scientific research agents. To address these challenges, we propose \textbf{EviTrace}, a pipeline that constructs complex, evidence-grounded research tasks through collaborative generation and verification, ensuring unambiguous visual references and essential evidence integration. We further collect verified tool-use trajectories through real-tool rollouts and systematic filtering. We train two \textbf{PaperTrail} agents by fine-tuning Qwen3.5-4B and Ministral~3 8B on these trajectories and then applying direct preference optimization. Both agents improve on their respective backbones across EpiBench, PaperMind, and the scientific-paper subset of MM-BrowseComp. The Qwen3.5 variant achieves state-of-the-art performance among the models up to 8B in our evaluation and outperforms the 35B Sage-A1.5 on three of four PaperMind tasks.
\end{abstract}

\begin{figure}[t]
    \centering
    \includegraphics[width=\columnwidth]
    {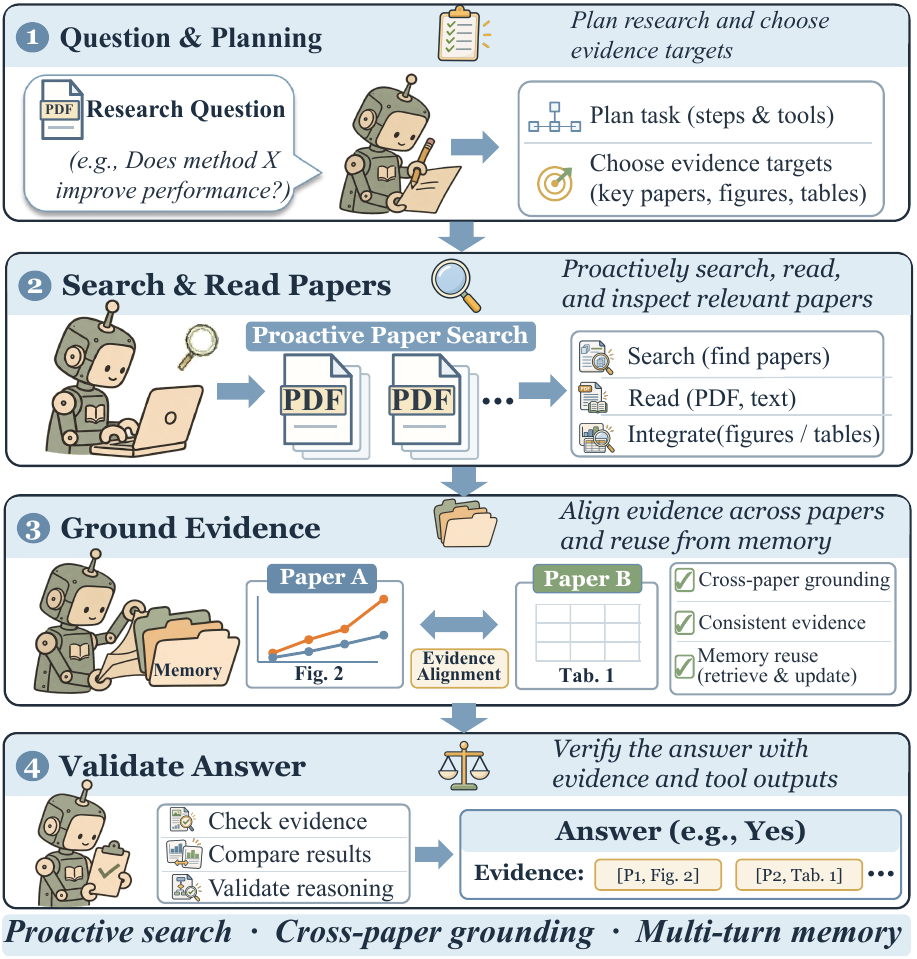}
    \caption{
    Overview of scientific research agent workflows.
    An agent plans research questions, searches and reads
    relevant papers, grounds findings across multiple sources,
    and validates conclusions against retrieved evidence.
    }
    \label{fig:papertrail_overview}
\end{figure}

\section{Introduction}

With the scientific literature growing, researchers must sift through an expanding body of work to identify relevant studies and compare findings across papers. Establishing whether a reported improvement holds across studies can be time-consuming, since each paper may use different datasets, baselines, or evaluation protocols. This burden creates a growing need for reliable scientific research agents that can help researchers locate relevant evidence, assess which results are comparable, and trace their conclusions back to the sources. As illustrated in Figure~\ref{fig:papertrail_overview},
such agents need to plan research steps, actively retrieve
and inspect relevant papers, align evidence across sources,
and validate their conclusions against the retrieved evidence. Recent work has trained deep research agents to gather and synthesize information through iterative use of search and browsing tools~\citep{sun-etal-2025-simpledeepsearcher,zheng-etal-2025-deepresearcher,pmlr-v306-huang26bx,pmlr-v306-yao26q}. Yet these agents still struggle with scientific questions whose answers depend on linking evidence across several papers, particularly when they must interpret multiple figures and tables in light of the experimental conditions described in the text.

To mitigate the limitations of conventional literature question answering, recent work has developed agents that can decide which papers to read and how to use the evidence they contain. PaSa and PaperScout learn to search for relevant studies and follow citations as new leads emerge~\citep{he-etal-2025-pasa,pan-etal-2026-paperscout}. SciRAG takes the next step from discovery to synthesis, using citation links to organize the retrieved papers and revising its answer against the supporting sources~\citep{ding-etal-2026-scirag}. More recent work has explored what agents can learn from the literature itself. SciResearcher trains an agent on conceptual and computational problems grounded in academic evidence~\citep{zheng2026sciresearcherscalingdeepresearch}, while DR Pixel trains a vision-language agent to retrieve and interpret rendered paper pages, preserving figures and tables alongside the surrounding text~\citep{hu2026drpixelpagenativedeep}. 
Together, these efforts have broadened the role of scientific literature agents from finding relevant papers to synthesizing findings across studies and interpreting results presented in figures and tables.

\begin{table*}[t]
\centering
\scriptsize
\setlength{\tabcolsep}{4pt}
\renewcommand{\arraystretch}{1.3}

\caption{
Comparison of EviTrace with existing scientific literature
datasets and agent training resources.
SPU denotes Structured Paper Units, and CG denotes an
explicit Citation Graph used for task planning.
Cross-Fig./Table indicates tasks requiring joint reasoning
over at least two distinct figures or tables.
Cross-disciplinary indicates tasks requiring evidence
integration across at least two scientific disciplines.
UVR denotes Unambiguous Visual Reference, and JNE denotes
Jointly Necessary Evidence.
}
\label{tab:related_work_comparison}

\resizebox{\textwidth}{!}{%
\begin{tabular}{l c cc cccc cccc}
\toprule

\multirow{2}{*}{\textbf{Dataset / Work}}
&
\multirow{2}{*}{\textbf{Training}}
&
\multicolumn{2}{c}{\textbf{Paper Representation}}
&
\multicolumn{4}{c}{\textbf{Task Capability}}
&
\multicolumn{4}{c}{\textbf{Training Supervision}}
\\

\cmidrule(lr){3-4}
\cmidrule(lr){5-8}
\cmidrule(lr){9-12}

&
&
\textbf{SPU}
&
\textbf{CG}
&
\textbf{Cross-paper}
&
\textbf{Cross-Fig./Table}
&
\textbf{Cross-disc.}
&
\textbf{Multi-turn}
&
\textbf{UVR}
&
\textbf{JNE}
&
\textbf{Tool Traces}
&
\textbf{Pref. Pairs}
\\

\midrule

SPIQA
& \yes
& \yes & \no
& \no & \no & \no & \no
& \no & \no & \no & \no
\\

M3SciQA
& \no
& \no & \no
& \yes & \no & \no & \no
& \no & \no & \no & \no
\\

SciMDR
& \yes
& \yes & \no
& \no & \no & \no & \no
& \no & \no & \no & \no
\\

PaperScope
& \no
& \no & \no
& \yes & \yes & \no & \no
& \no & \no & \no & \no
\\

PaperArena
& \no
& \no & \no
& \yes & \no & \no & \no
& \no & \no & \no & \no
\\

PaperMind
& \no
& \no & \no
& \yes & \no & \no & \no
& \no & \no & \no & \no
\\

EpiBench
& \no
& \no & \no
& \yes & \yes & \no & \yes
& \no & \no & \no & \no
\\

SciResearcher
& \yes
& \no & \no
& \yes & \no & \no & \no
& \no & \no & \yes & \no
\\

\midrule

\rowcolor{green!7}
\textbf{EviTrace (Ours)}
& \yes
& \yes & \yes
& \yes & \yes & \yes & \yes
& \yes & \yes & \yes & \yes
\\

\bottomrule
\end{tabular}%
}

\footnotesize
\textcolor{green!50!black}{\ding{51}} Supported
\hspace{1.2em}
\textcolor{red!75!black}{\ding{55}} Not supported.

\end{table*}

Despite this progress, existing approaches still leave three important challenges unresolved. \textbf{(Challenge 1) Insufficient complex scientific task coverage.} Existing scientific QA resources often focus on individual papers~\citep{pramanick2024spiqa}, isolated figures, or relatively constrained question-answering settings. Although recent benchmarks have introduced multi-document and multimodal tasks~\citep{li-etal-2024-m3sciqa,xiong-etal-2026-paperscope}, there remains a need for high-quality research tasks that jointly require identifying specific visual targets, integrating complementary evidence across multiple papers and figures, and deriving conclusions grounded in the combined evidence. \textbf{(Challenge 2) Limited training data for evidence-grounded tool use.} Recent benchmarks evaluate scientific research workflows in which agents search the literature, follow citations, parse PDFs, and consult figures and tables to assemble evidence across papers~\citep{10.1007/978-3-032-36846-1_14,wang2026paperarenaevaluationbenchmarktoolaugmented}. Yet training data for these workflows remain scarce, particularly examples that pair verified cross-paper questions with execution traces showing which tools the agent called, what each call returned, and how the retrieved evidence supports the answer.
\textbf{(Challenge 3) Limited capability of existing scientific research agents.} Existing agents struggle to coordinate the steps of a scientific investigation. An agent may retrieve a relevant paper but fail to identify what evidence is still missing, locate it in a figure or table from another study, or use it to revise an earlier conclusion. Reliable performance requires the agent to plan its next action, interpret each finding in its experimental context, and carry that evidence forward across successive steps. 

\textbf{To address Challenge~1}, we introduce \textbf{EviTrace}, a pipeline for constructing evidence-grounded training data from scientific papers. EviTrace builds tasks around two requirements. \textbf{Unambiguous Visual Reference (UVR)} requires the question to identify a unique curve, bar, or table entry through its visual properties or relations without naming it directly. \textbf{Jointly Necessary Evidence (JNE)} requires the answer to depend on evidence from multiple figures, tables, or papers, such that removing any designated evidence unit leaves the answer underdetermined. A multi-agent pipeline plans and generates each task, checks that the visual reference is unambiguous and each required piece of evidence is necessary, and submits the task for independent review. \textbf{To address Challenge~2}, we run each verified task five times with real research tools, recording each tool call, its arguments, and the observation it returns. We select demonstrations based on answer quality and tool execution, then pair successful and unsuccessful attempts at the same task for preference training. \textbf{To address Challenge~3}, we train \textbf{PaperTrail} on two backbones, Qwen3.5-4B and Ministral~3 8B. We use the verified trajectories and preference pairs to teach each agent to identify missing evidence, choose its next tool call, and interpret findings in their experimental context. A comparison with existing scientific literature datasets
and agent training resources is presented in
Table~\ref{tab:related_work_comparison}.
EviTrace uniquely combines structured paper representations,
cross-paper and cross-figure/table reasoning, cross-disciplinary
tasks, and multi-turn interactions with explicit task verification
and real-tool training trajectories.

Our contributions are summarized as follows:
\begin{itemize}
    \item \textbf{Evidence-grounded task construction.} We introduce EviTrace, a multi-agent pipeline that constructs multimodal research tasks around UVR and JNE and verifies both requirements through targeted checks and independent review.

    \item \textbf{Verified real-tool interaction trajectories.} We develop a rollout and filtering process that transforms verified scientific tasks into actual tool-use trajectories, preserving intermediate observations and enabling the construction of both supervised and preference-based training signals.

    \item \textbf{Scientific research agents.} We train two PaperTrail variants that improve on their respective backbones across all three benchmarks. The Qwen3.5-4B variant leads on ten of the eleven reported metrics among models up to 8B and outperforms the 35B Sage-A1.5 on three of four PaperMind tasks.
\end{itemize}

\begin{figure*}[t]
    \centering
    \includegraphics[width=\textwidth]{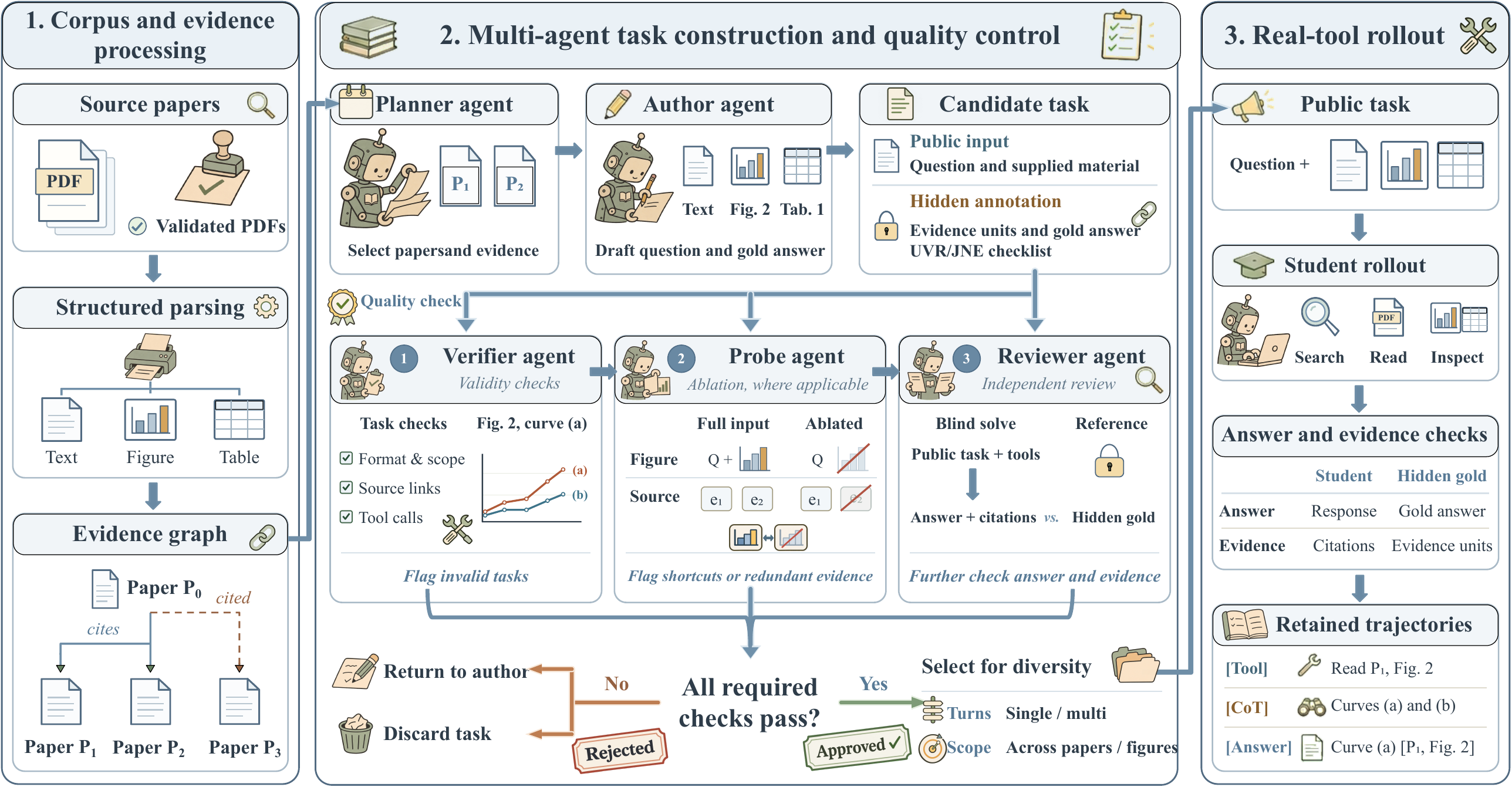}
    \caption{
        Overview of EviTrace.
        Left: scientific papers are parsed into structured text, figure, and table units, with citation relationships organized into an evidence graph.
        Center: a multi-agent framework constructs and verifies research tasks through task planning, authoring, validity checks, UVR and JNE probes, and independent review.
        Right: a student agent solves accepted tasks using real research tools. We record tool calls, observations, and final answers. We select successful demonstrations for supervised training and pair successful and unsuccessful attempts at the same task for preference training.
        }
    \label{fig:evitrace_pipeline}
\end{figure*}

\section{Related Work}

\subsection{Research Agents for Scientific Literature}

Recent work has expanded the role of scientific literature agents from retrieving relevant passages to comparing experimental findings across papers and assessing the evidence behind them. PaperQA answers scientific questions using passages retrieved from the literature~\citep{lala2023paperqa}. To identify the relevant studies, PaSa learns to choose among issuing a query, reading a candidate paper, and following its references~\citep{he-etal-2025-pasa}. Once several studies are in view, PaperQA2 can search for findings that contradict a claim~\citep{skarlinski2024languageagentsachievesuperhuman}, and OpenScholar uses retrieved evidence and iterative feedback to revise a synthesis across papers~\citep{asai2024openscholarsynthesizingscientificliterature}. To incorporate results reported visually, Doc-Researcher gathers evidence from text, figures, and tables across documents~\citep{dong-2026-docresearcher}, while DR Pixel retrieves and reads rendered pages directly~\citep{hu2026drpixelpagenativedeep}. Coordinating these capabilities remains difficult. PaperArena documents errors in the order of tool calls during scientific investigations~\citep{wang2026paperarenaevaluationbenchmarktoolaugmented}, and the strongest model in the original EpiBench evaluation answered every turn correctly in only 29.23\% of hard episodes~\citep{10.1007/978-3-032-36846-1_14}. Teacher demonstrations can also mix essential observations with redundant searches and failed attempts, obscuring which steps support a conclusion~\citep{hu2026drpixelpagenativedeep}.

\subsection{Task and Trajectory Construction for Agent Training}

WebDancer synthesizes questions that require browsing and samples tool-use trajectories to answer them~\citep{NEURIPS2025_af043aee}. Sampling several trajectories for the same question also enables preference learning, as WebThinker demonstrates by ranking alternative search paths~\citep{NEURIPS2025_ae03bdef}. For multimodal search, MM-DeepResearch links images and text to generate questions, then uses tool specialists to explore solutions through tree search~\citep{pmlr-v306-yao26q}. In scientific search, PaperSearchQA constructs verifiable factoid questions over biomedical abstracts~\citep{burgess-etal-2026-papersearchqa}. Moving to full papers, SciMDR generates questions from individual claims and pairs them with the full source document~\citep{chen-etal-2026-scimdr}, while SciResearcher draws on the literature to construct conceptual and computational problems~\citep{zheng2026sciresearcherscalingdeepresearch}. Few training datasets pair cross-paper comparisons with verified traces showing how an agent obtained each required figure or table. Such examples are costly to construct because they require aligning experimental conditions across papers, testing whether each source is necessary, and executing the tools to check that their outputs support the comparison.

\section{EviTrace: Dataset Construction}
\label{sec:evitrace}

EviTrace consists of three stages: corpus and evidence
processing, multi-agent task construction and quality
control, and real-tool rollout for trajectory collection.
Figure~\ref{fig:evitrace_pipeline} illustrates the overall
pipeline and the interactions among its components.

\subsection{Corpus and Evidence Processing}
\label{sec:corpus_evidence}

We collected 2,836 scientific papers through Google Scholar, arXiv~\citep{Ginsparg2011}, and OpenReview~\citep{soergel2013open}. For each PDF, we extracted the title, authors, publication year, and reference list. We also parsed the document into individually addressable \emph{evidence units}, including text passages, figures, and tables. Each unit retains its location in the source paper, and each figure or table is paired with its caption. We matched bibliographic references to papers in the corpus to construct a directed citation graph, then linked each paper to its evidence units. These links allow the task planner to follow a citation from one paper to another and locate the specific passage, figure, or table needed for a comparison. To prevent data leakage, we excluded all papers associated with the evaluation tasks in EpiBench, PaperMind, and MM-BrowseComp from our training corpus.

\subsection{Multi-Agent Task Construction and Quality Control}
\label{sec:task_construction}

\paragraph{Task planning and authoring.}
EviTrace assigns five roles to agents powered by GPT-6.1 Sol~\citep{openai_gpt61sol}. The \emph{Task Planner} selects papers and evidence units, identifies the inference that connects them, and specifies whether the task requires one or multiple turns. Two criteria guide this process where applicable. \textbf{Unambiguous Visual Reference (UVR)} requires a description that uniquely identifies a visual target from its properties or relations without revealing its label. For example, a question may refer to the curve with the largest increase between two marked budgets. \textbf{Jointly Necessary Evidence (JNE)} requires a combination of evidence units such that withholding any designated unit leaves the answer underdetermined. The \emph{Author Agent} uses the plan to write the question and a reference answer linked to its supporting evidence. The public task contains the question and any supplied passages, figures, or tables. The hidden annotation records the reference answer, evidence units, and UVR/JNE checklist.

\paragraph{Verification and independent review.}
The \emph{Verifier Agent} checks the task format, resolves each evidence link, verifies that the visual description identifies a unique target, and checks whether the required material is accessible with the available tools. The \emph{Probe Agent} tests whether the designated inputs are necessary. For UVR, it withholds the visual input and checks whether the wording alone reveals the target. For JNE, it removes one evidence unit at a time and checks whether the remaining units still determine the answer. Finally, the \emph{Reviewer Agent} solves the public task with research tools before consulting the hidden annotation to compare both its answer and its supporting evidence. Candidates that fail a required check undergo revision and rechecking or are discarded. We select verified tasks across interaction types and evidence sources, yielding approximately 6k evidence-annotated question--answer pairs. These span single-turn and multi-turn investigations and include questions that require successive tool calls to compare results across papers, figures, tables, and text. Two PhD candidates assessed answer quality and evidence necessity (Appendix~\ref{app:human_validation}).

\subsection{Real-Tool Rollouts}
\label{sec:rollout_filtering}

We use Qwen4-Max~\citep{qwen4} to generate five rollouts for each verified task. Given only the public task, the model can search for papers, open web pages, extract PDF content, retrieve relevant passages, and inspect figures and tables using five research tools (Appendix~\ref{app:research_tools}, Table~\ref{tab:research_tools}). Each rollout records the model's long-form reasoning, its tool calls and their returned observations, and its final answer. This yields approximately 15530 verified trajectories.

For tasks whose five rollouts include both successful and unsuccessful attempts, we also construct same-task preference pairs for direct preference optimization~\citep{NEURIPS2023_a85b405e}. The preferred trajectory passes both the answer and evidence checks. The rejected trajectory fails at least one, including cases where the model reaches the correct answer but cites evidence that does not support it. This procedure yields 5054 preference pairs.

\begin{figure}[t]
    \centering

    \begin{minipage}[t]{0.48\columnwidth}
        \centering
        \includegraphics[width=\linewidth]
        {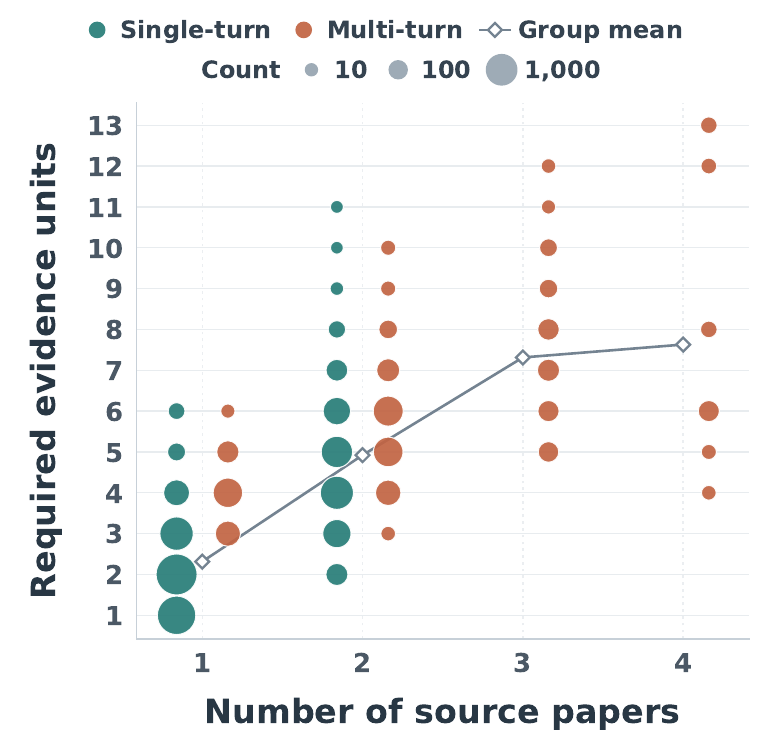}
        \par
        \small (a) Task complexity distribution.
    \end{minipage}
    \hfill
    \begin{minipage}[t]{0.48\columnwidth}
        \centering
        \includegraphics[width=\linewidth]
        {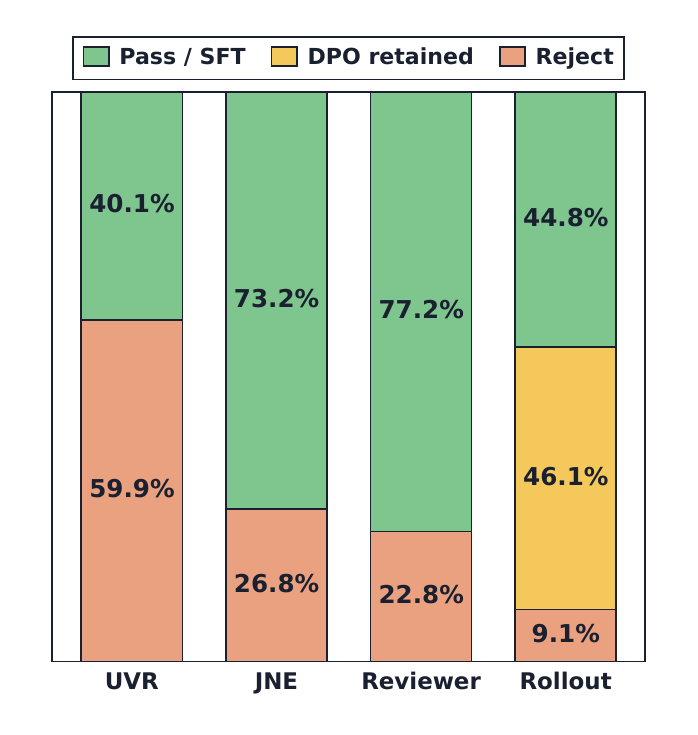}
        \par
        \small (b) Quality control outcomes.
    \end{minipage}

    \vspace{0.5em}

    \begin{minipage}{\columnwidth}
        \centering
        \includegraphics[width=\linewidth]
        {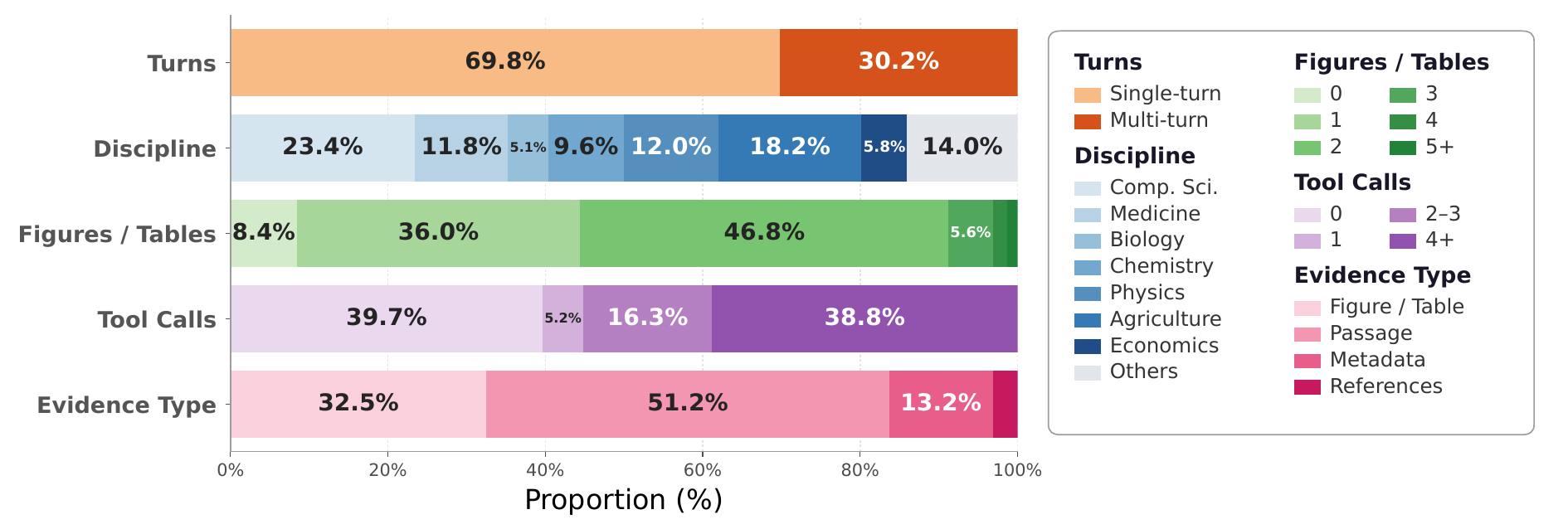}
        \par
        \small (c) Dataset composition.
    \end{minipage}

    \caption{
    Statistics of EviTrace.
    (a) Distribution of tasks by the number of source papers
    and required evidence units, with bubble size indicating
    task frequency.
    (b) Outcomes of UVR, JNE, independent review, and rollout
    filtering.
    (c) Distribution of task types, scientific disciplines,
    required figures and tables, tool calls, and evidence types.
    }
    \label{fig:evitrace_statistics}
\end{figure}

\subsection{Dataset Statistics}
\label{sec:dataset_statistics}

EviTrace contains 15,530 supervised turns, including 10,493 with access to tools, and 5,054 preference pairs. Figure~\ref{fig:evitrace_statistics}(a) shows how many papers and evidence units each task requires. Panel~(b) reports the outcomes of task verification, independent review, and rollout filtering. Panel~(c) breaks down the training data by interaction type, discipline, visual evidence, and tool use.

\section{Experimental Results}
\label{sec:experimental_results}

\subsection{Experimental Setup}
\label{sec:experimental_setup}

\paragraph{Baselines.}
We train two PaperTrail agents by fine-tuning Qwen3.5-4B~\citep{qwen3.5} and Ministral~3 8B~\citep{liu2026ministral3} on EviTrace. Our baselines fall into three groups. The base models include the original backbones, their larger variants (Qwen3.5-9B and Ministral~3 14B), and Gemma~4 E4B~\citep{gemmateam2026gemma4}. The deep research agents are OpenSearch-VL-8B~\citep{chen2026opensearchvlopenrecipefrontier}, SimpleSearch-VL-8B~\citep{dai2026simplesearchvlsimplerecipemultimodal}, and Vision-DeepResearch-8B~\citep{pmlr-v306-huang26bx}. The scientific paper agents are Agents-A1-4B~\citep{bai2026scalinghorizonparametersreaching}, DR-Tulu2-4B-vision~\citep{drtulu2}, and Sage-A1.5 (35B)~\citep{lou2026sagea15longhorizonexecutionscientific}.

\begin{table*}[t]
\centering
\small
\setlength{\tabcolsep}{2.2pt}
\renewcommand{\arraystretch}{1.32}
\definecolor{PTGain}{RGB}{188,32,43}
\newcommand{\ptscore}[2]{\textbf{#1}\kern0.8pt\raisebox{0.7ex}{\scalebox{0.90}[1]{\color{PTGain}\fontsize{7.2}{7.4}\selectfont +#2}}}
\definecolor{PaperViolet}{RGB}{240,236,250}
\definecolor{PaperVioletDark}{RGB}{100,75,147}
\newcommand{\scorehead}[1]{\makebox[2.2em]{\textbf{#1}}}

\caption{Main results on EpiBench, PaperMind, and MM-BrowseComp (scientific papers). Red superscripts show relative gains over each backbone. Ministral's SA gain is in percentage points (pp) from a zero baseline.}
\label{tab:main_results}

\resizebox{\textwidth}{!}{%
\begin{tabular}{l c ccc ccccc ccc}
\toprule
\multirow{2}{*}{\textbf{Model}}
  & \multirow{2}{*}{\textbf{Size}}
  & \multicolumn{3}{c}{\textbf{EpiBench} (\%)}
  & \multicolumn{5}{c}{\textbf{PaperMind} (/5)}
  & \multicolumn{3}{c}{\textbf{MM-BrowseComp} (\%)} \\
\cmidrule(lr){3-5}\cmidrule(lr){6-10}\cmidrule(lr){11-13}
  & & \textbf{T-ACC} & \textbf{ESR} & \textbf{EC}
  & \scorehead{Q1} & \scorehead{Q2} & \scorehead{Q3} & \scorehead{Q4} & \makebox[2.65em]{\textbf{OA}}
  & \makebox[2.65em]{\textbf{OA}} & \scorehead{SA} & \textbf{Checklist} \\
\midrule
\rowcolor{BaseBlue}
\multicolumn{13}{l}{\textcolor{BaseBlueDark}{\textbf{Base Models}}} \\
\rowcolor{BaseBlue!55}
Qwen3.5 & 4B
  & 51.13 & 7.84 & 44.79   & 3.255 & 2.536 & 3.324 & 2.588 & 2.976   & 5.45 & 0.91 & 12.73 \\
\rowcolor{BaseBlue!55}
Gemma 4 & E4B
  & 44.33 & 8.82 & 37.81   & 3.008 & 2.355 & 3.061 & 2.354 & 2.748   & 2.73 & 0.00 & 3.64 \\
\rowcolor{BaseBlue!55}
Ministral 3 & 8B
  & 35.26 & 1.96 & 37.45   & 3.080 & 2.366 & 3.240 & 2.401 & 2.823   & 5.45 & 0.00 & 2.05 \\
\rowcolor{BaseBlue!55}
Qwen3.5 & \textbf{9B}
  & 67.01 & 24.51 & 50.43   & 3.336 & 2.682 & 3.677 & 2.772 & 3.150   & 5.45 & 1.82 & 12.42 \\
\rowcolor{BaseBlue!55}
Ministral 3 & \textbf{14B}
  & 45.57 & 6.86 & 39.59   & 3.251 & 2.508 & 3.509 & 2.622 & 3.012   & 3.64 & 0.00 & 2.12 \\
\addlinespace[2pt]
\rowcolor{AgentGreen}
\multicolumn{13}{l}{\textcolor{AgentGreenDark}{\textbf{Deep Research Agents}}} \\
\rowcolor{AgentGreen!55}
OpenSearch-VL & 8B
  & 30.93 & 2.94 & 34.96   & 2.859 & 2.393 & 2.564 & 1.997 & 2.560   & 0.00 & 0.00 & 0.00 \\
\rowcolor{AgentGreen!55}
SimpleSearch-VL & 8B
  & 51.96 & 9.80 & 45.38   & 2.926 & 2.417 & 3.020 & 2.095 & 2.705   & 9.09 & 0.00 & 8.71 \\
\rowcolor{AgentGreen!55}
Vision-DeepResearch & 8B
  & 5.77 & 0.98 & 32.55   & 2.013 & 0.913 & 0.913 & 0.861 & 1.298   & 0.00 & 0.00 & 2.27 \\
\addlinespace[2pt]
\rowcolor{PaperViolet}
\multicolumn{13}{l}{\textcolor{PaperVioletDark}{\textbf{Scientific Paper Agents}}} \\
\rowcolor{PaperViolet!55}
Agents-A1 & 4B
  & 38.35 & 7.84 & 60.61   & 3.172 & 2.486 & 1.650 & 1.269 & 2.423   & 0.91 & 0.91 & 0.91 \\
\rowcolor{PaperViolet!55}
DR-Tulu2-vision & 4B
  & 57.32 & 12.75 & 67.62   & 3.243 & 2.600 & 1.512 & 1.296 & 2.456   & 5.45 & 1.82 & 4.47 \\
\rowcolor{PaperViolet!55}
Sage-A1.5 & \textbf{35B}
  & 70.31 & 29.41 & 54.64   & 3.322 & 2.763 & 3.332 & 2.378 & 3.055   & 10.91 & 10.00 & 16.36 \\
\addlinespace[2pt]
\rowcolor{OursOrange}
\multicolumn{13}{l}{\textcolor{OursOrangeDark!85!black}{\textbf{PaperTrail (Ours)}}} \\
\rowcolor{OursOrange!55}
\textbf{PaperTrail (Qwen3.5)} & \textbf{4B}
  & \ptscore{63.09}{23.4\%} & \ptscore{15.69}{100\%} & \ptscore{57.60}{28.6\%}
  & \ptscore{3.392}{4.2\%} & \ptscore{2.714}{7\%} & \ptscore{3.989}{20\%} & \ptscore{3.082}{19.1\%} & \ptscore{3.281}{10.2\%}
  & \ptscore{13.64}{150\%} & \ptscore{4.55}{400\%} & \ptscore{31.21}{145.2\%} \\
\rowcolor{OursOrange!55}
\textbf{PaperTrail (Ministral 3)} & \textbf{8B}
  & \ptscore{51.13}{45\%} & \ptscore{9.80}{400\%} & \ptscore{60.70}{62.1\%}
  & \ptscore{3.307}{7.4\%} & \ptscore{2.392}{1.1\%} & \ptscore{3.715}{14.7\%} & \ptscore{2.759}{14.9\%} & \ptscore{3.055}{8.2\%}
  & \ptscore{7.27}{33.4\%} & \ptscore{0.91}{0.91\,pp} & \ptscore{13.18}{542.9\%} \\
\bottomrule
\end{tabular}%
}
\end{table*}

\paragraph{Two-stage training.}
For both backbones, we first perform supervised fine-tuning (SFT) on EviTrace tool-use trajectories and then apply direct preference optimization (DPO). Table~\ref{tab:main_results} reports results for the final SFT~+~DPO checkpoints. Appendix~\ref{app:training_details} describes the training procedure in detail.

\paragraph{Benchmarks and metrics.}
On EpiBench~\citep{10.1007/978-3-032-36846-1_14}, T-ACC and ESR measure the fractions of correct turns and fully solved episodes. EC measures evidence coverage on correct turns.

On PaperMind~\citep{zhao-etal-2026-papermind}, models answer Q1 (multimodal grounding) and Q2 (experimental interpretation) directly from the supplied text and figures without tools. Q3 (cross-source evidence reasoning) and Q4 (critical assessment) require tool calls. OA averages all question scores.

On the scientific-paper subset of MM-BrowseComp~\citep{li-etal-2026-mm}, OA measures answer accuracy. SA also requires a complete checklist. Checklist measures the mean fraction of items completed per question. See Appendix~\ref{app:evaluation_details} for the full evaluation protocol and scoring rules.

\subsection{Main Results}
\label{sec:main_results}

As shown in Table~\ref{tab:main_results}, both PaperTrail variants outperform their respective backbones on all eleven metrics, with substantial gains in task success and evidence coverage. On EpiBench, the episode success rate doubles for Qwen3.5 and increases fivefold for Ministral. Both variants also improve EpiBench evidence correctness (EC) by over 12 percentage points and more than double the fraction of checklist items completed on MM-BrowseComp.

Compared to the three general-purpose deep research agents, PaperTrail (Qwen3.5) scores higher on all eleven metrics. It also outperforms both scientific paper agents with up to 8B parameters on every metric except EC and surpasses the 35B Sage-A1.5 on seven of eleven metrics. Within their respective model families, the 4B and 8B PaperTrail agents outperform Qwen3.5-9B and Ministral~3 14B on nine and ten metrics, respectively. These results highlight the value of EviTrace for training smaller models to answer questions that require retrieving and integrating evidence across scientific papers.

\begin{figure*}[!t]
    \centering
    \includegraphics[width=\textwidth]{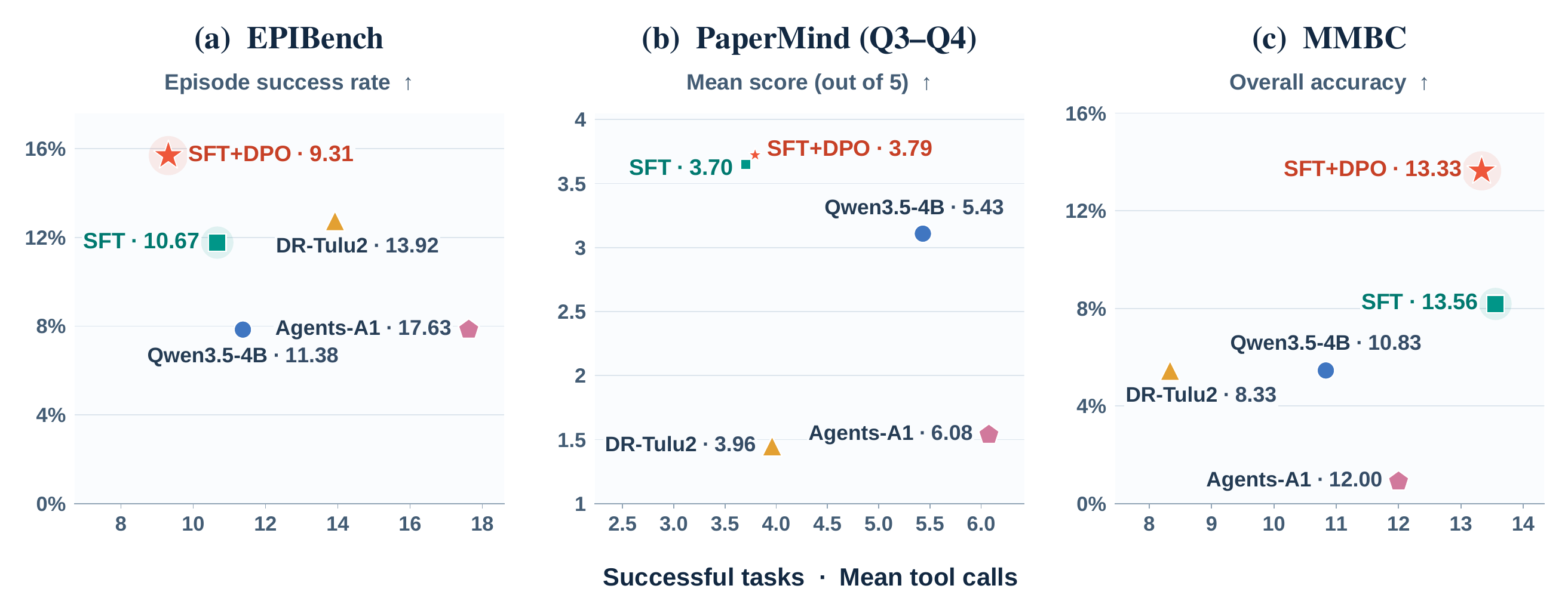}
    \caption{Tool use and task performance. Each point represents a model. The horizontal axis averages tool calls over that model's successful tasks. The vertical axis shows episode success on EpiBench, mean score on PaperMind's cross-source reasoning and critical assessment tasks, and overall accuracy on MM-BrowseComp (MMBC).}
    \label{fig:tool_use}
\end{figure*}

\begin{figure}[t]
    \centering
    \includegraphics[width=\columnwidth]{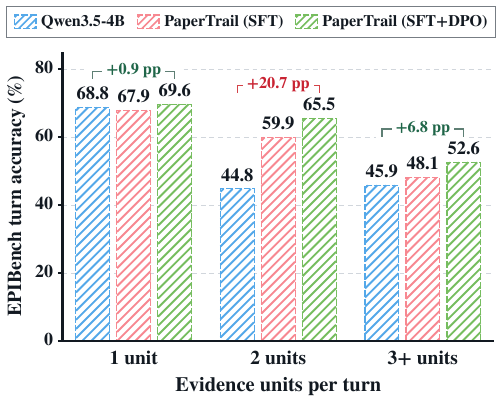}
    \caption{EpiBench turn accuracy by required evidence count. Brackets show PaperTrail's gain over the backbone after SFT and DPO, in percentage points (pp).}
    \label{fig:evidence_units}
\end{figure}

\subsection{Ablation Studies}
\label{sec:ablation_studies}

\begin{table}[!ht]
    \centering
    \caption{Relative change ($\Delta$) from each base model. We report Ministral's SA gain in percentage points (pp) because its baseline is zero.}
    \label{tab:stage_ablation}
    \small
    \setlength{\tabcolsep}{2.2pt}
    \renewcommand{\arraystretch}{1.08}
    \newcommand{\ablmetric}[2]{\begin{tabular}[b]{@{}l@{}}\scriptsize\color{black!75}#1\\[-2pt]\textbf{#2}\end{tabular}}
    \begin{tabular*}{\columnwidth}{@{\extracolsep{\fill}}lcccc@{}}
    \toprule
    \multirow{2}{*}{\textbf{Metric}}
        & \multicolumn{2}{c}{\textcolor{BaseBlueDark!85!black}{\textbf{Qwen3.5-4B}}}
        & \multicolumn{2}{c@{}}{\textcolor{OursOrangeDark!85!black}{\textbf{Ministral 3 8B}}} \\
    \cmidrule(lr){2-3}\cmidrule(l){4-5}
        & \textbf{SFT} & \textbf{SFT+DPO} & \textbf{SFT} & \textbf{SFT+DPO} \\
    \midrule
    \ablmetric{EpiBench}{ESR}
        & +50\% & \textbf{+100\%} & +250\% & \textbf{+400\%} \\
    \textbf{EC}
        & +28.5\% & \textbf{+28.6\%} & +50\% & \textbf{+62.1\%} \\
    \cmidrule{1-5}
    \ablmetric{PaperMind}{OA}
        & +8.5\% & \textbf{+10.2\%} & +5.6\% & \textbf{+8.2\%} \\
    \cmidrule{1-5}
    \ablmetric{MM-BrowseComp}{OA}
        & +50\% & \textbf{+150\%} & $-$33.2\% & \textbf{+33.4\%} \\
    \textbf{SA}
        & +300\% & \textbf{+400\%} & \textbf{+0.91}\,pp & \textbf{+0.91}\,pp \\
    \bottomrule
    \end{tabular*}
\end{table}

We compare both training stages with each base model (Table~\ref{tab:stage_ablation}). SFT accounts for most of the gain in evidence correctness on EpiBench. DPO further improves episode success and PaperMind scores for both models. On MM-BrowseComp, DPO extends Qwen3.5's gain in overall accuracy and reverses Ministral's decline after SFT.

\section{Analysis}
In Figures~\ref{fig:tool_use}--\ref{fig:failure_counts}, PaperTrail denotes the Qwen3.5-4B variant at the SFT and SFT~+~DPO stages.
\subsection{Reasoning over Multiple Evidence Units}
\label{sec:evidence_units}

We group EpiBench turns by the number of evidence units needed to answer each question. Figure~\ref{fig:evidence_units} shows that PaperTrail gains little over its backbone when a single unit suffices. The largest improvement comes when two units are required. SFT closes most of the gap between these groups. After DPO, PaperTrail is nearly as accurate on turns requiring two units as on those requiring one.

PaperTrail's accuracy gain over the backbone is smaller on turns requiring three or more evidence units than on those requiring exactly two. These turns likely pose a greater challenge because the agent must locate each finding and keep track of the conditions under which it holds. EviTrace trains this skill through tasks in which no single piece of evidence suffices (Section~\ref{sec:task_construction}). The gains on these multi-evidence turns, together with higher evidence correctness (Table~\ref{tab:main_results}), suggest that this training helps PaperTrail retrieve complementary evidence and interpret it jointly.

\subsection{Tool Calls and Task Performance}
\label{sec:tool_use}

We compare task performance and mean tool calls per successful task for Qwen3.5-4B and both PaperTrail checkpoints (Figure~\ref{fig:tool_use}). On EpiBench and PaperMind Q3--Q4, both checkpoints outperform the backbone with fewer calls. On MM-BrowseComp, both achieve higher accuracy with more calls. Its long-horizon tasks often require agents to follow leads across multiple sources, so additional calls may improve accuracy by helping agents locate and verify missing evidence. These patterns suggest that training helps PaperTrail adapt its search effort to task demands, avoiding both premature stopping and redundant searches.

\begin{figure*}[!t]
    \centering
    \includegraphics[width=\textwidth]{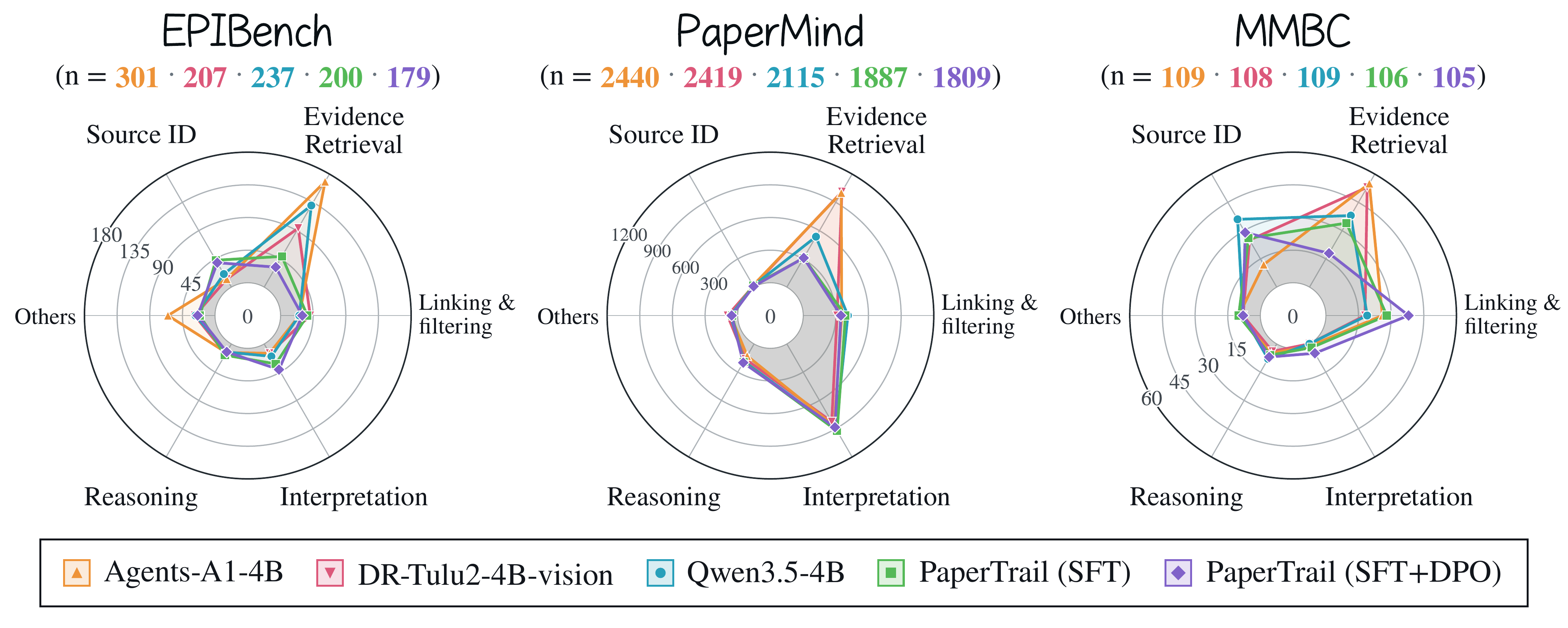}
    \caption{Error counts by category on EpiBench (left), PaperMind (center), and the scientific-paper subset of MM-BrowseComp (MMBC, right). Each panel uses its own radial scale. The colored totals ($n$) follow the model order in the legend.}
    \label{fig:failure_counts}
\end{figure*}

\begin{figure}[!t]
    \centering
    \includegraphics[width=\columnwidth]{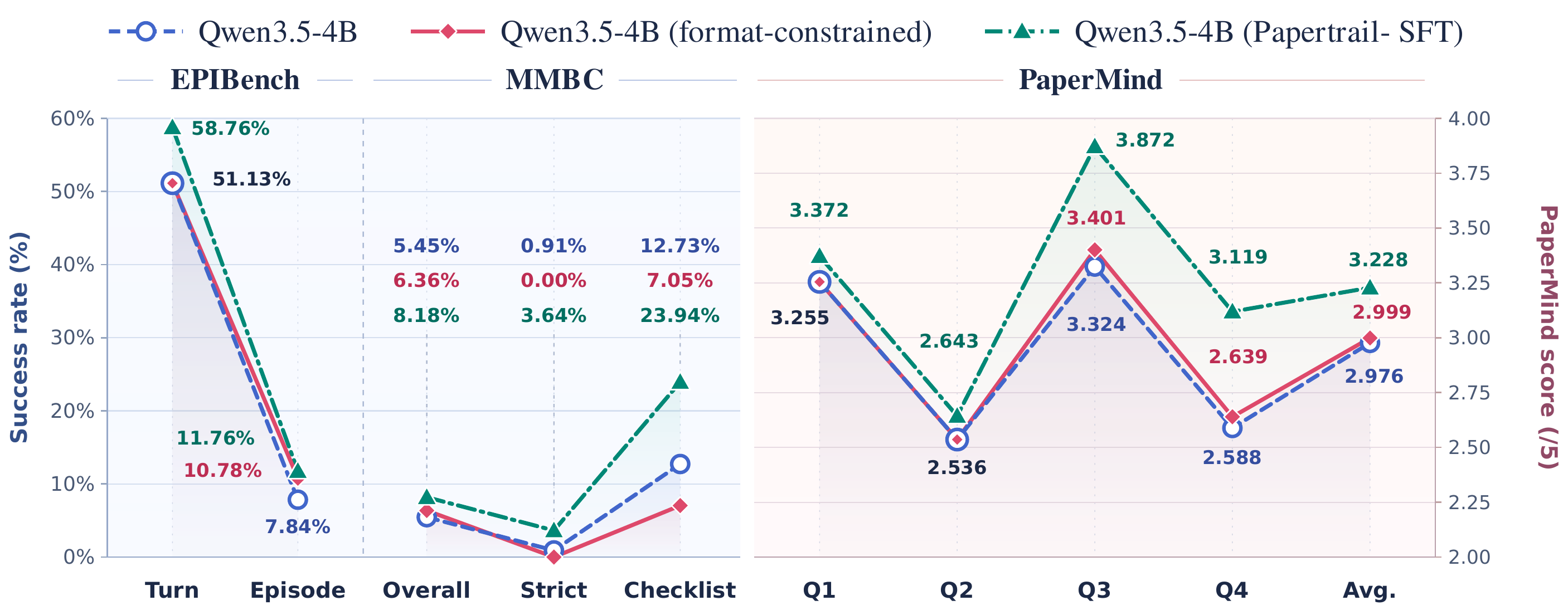}
    \caption{Qwen3.5-4B with and without a tool-call format constraint compared with PaperTrail (SFT). The two Qwen3.5-4B variants overlap on EpiBench turn accuracy and PaperMind Q1 and Q2. MMBC denotes the scientific-paper subset of MM-BrowseComp.}
    \label{fig:tool_format}
\end{figure}

\subsection{Distinguishing Tool-Format Learning from Evidence Reasoning}
\label{sec:tool_format}

To isolate the effect of tool-call formatting, we enforce the required format at inference time without updating the weights of Qwen3.5-4B. The format error rate falls from \textbf{2.847\%} for the original model to \textbf{\textless{}0.1\%} with the constraint. PaperTrail (SFT) also achieves a format error rate of \textbf{\textless{}0.1\%}.

To test whether SFT also improves evidence collection, we compare PaperTrail (SFT) with the format-constrained model across all three benchmarks (Figure~\ref{fig:tool_format}). PaperTrail (SFT) outperforms the constrained model on all ten metrics, with particularly clear gains in cross-source reasoning on PaperMind and checklist completion on MM-BrowseComp. Since both models rarely make formatting errors, these results suggest that training on EviTrace helps the model use tools more effectively to retrieve and integrate evidence across sources.

\subsection{Failure Analysis across Research Workflows}
\label{sec:failure_analysis}

We analyze errors made by Agents-A1-4B, DR-Tulu2-4B-vision, Qwen3.5-4B, and the SFT and SFT~+~DPO checkpoints of PaperTrail (Qwen3.5) across all three benchmarks. The six categories are \textbf{source identification}, \textbf{evidence retrieval}, \textbf{linking and filtering}, \textbf{evidence interpretation}, \textbf{reasoning and calculation}, and \textbf{other errors}. Appendix~\ref{app:error_categories} defines each category.

Figure~\ref{fig:failure_counts} shows that \textbf{evidence retrieval} accounts for the largest drop in error counts on all three benchmarks. Relative to Qwen3.5-4B, PaperTrail (SFT~+~DPO) makes 75.4\% fewer retrieval errors on EpiBench, 42.0\% fewer on PaperMind, and 52.6\% fewer on MM-BrowseComp. Most of the reduction on EpiBench and all of it on PaperMind occur during SFT, whereas the largest gain on MM-BrowseComp comes after DPO. EviTrace preserves the observations that guide each subsequent tool call. For example, a retrieved passage can point the agent to a particular figure in a cited paper. Learning from these sequences may help the model locate the passages, figures, and tables it needs.

\section{Conclusion}

We introduced EviTrace, a pipeline that constructs research questions from scientific papers, verifies the evidence they require, and records how agents use tools to answer them. We trained two PaperTrail agents on the resulting trajectories and preference pairs. Both outperformed their respective backbones on every metric across three benchmarks. Among the models up to 8B in our evaluation, the Qwen3.5-4B variant achieved state-of-the-art results on all three benchmarks. It also surpassed each general-purpose and paper-specific baseline in the 8B--35B range on most metrics. EviTrace thus provides a way to teach smaller agents to trace claims to their sources and integrate evidence across papers, figures, and tables.

\newpage

\bibliography{custom}

\clearpage
\appendix

\section{Training Details}
\label{app:training_details}

For both Qwen3.5-4B and Ministral~3 8B, we freeze the vision module and update all parameters of the language model. We run SFT for one epoch on 15,530 question--answer turns. The loss covers the assistant's reasoning, tool calls, and answers. User messages and tool outputs serve as context. We then run DPO for one epoch on 5,054 preference pairs, initializing each model from its final SFT checkpoint and using a frozen copy as the reference policy.

We use AdamW with BF16 mixed precision and limit sequences to 131,072 tokens. Learning rates decay linearly without warmup from $10^{-5}$ for SFT and $5\times10^{-7}$ for DPO. Each global batch contains eight sequences for SFT or eight pairs for DPO ($\beta=0.1$).

\section{Benchmarks and Evaluation Protocol}
\label{app:evaluation_details}

\paragraph{EpiBench.}
We evaluate 102 English episodes (485 turns) once. Each of the 383 nonfinal turns allows ten steps with tools to find papers and inspect figures, tables, and text. The final turn requires combining earlier evidence without tools. Unanswered turns count as incorrect. Following \citet[Eq.~1]{10.1007/978-3-032-36846-1_14}, we compute evidence correctness as
\begin{equation}
\label{eq:epibench_ec}
\mathrm{EC} =
\frac{\sum_{i=1}^{N}\sum_{t=1}^{T_i} y_{i,t}\,|\mathcal{E}_{i,t}\cap\mathcal{A}_{i,t}|}
     {\sum_{i=1}^{N}\sum_{t=1}^{T_i} y_{i,t}\,|\mathcal{E}_{i,t}|}.
\end{equation}
For each of $N$ complete, error-free episodes, $T_i$ counts nonfinal turns and $y_{i,t}$ indicates a correct answer. $\mathcal{E}_{i,t}$ contains the required units and $\mathcal{A}_{i,t}$ those accessed by turn $t$ according to the inputs and tool traces.

\paragraph{PaperMind.}
We evaluate 3,098 questions once each. Agents answer Q1 (multimodal grounding, 1,100) and Q2 (experimental interpretation, 995) from text and figures without tools. Q3 (cross-source evidence reasoning, 709) and Q4 (critical assessment, 294) require tools, with access to the paper PDF and up to six steps per question. OA averages all scores out of five.

\paragraph{MM-BrowseComp.}
The 22 scientific-paper questions require web searches for textual and visual evidence, with up to ten steps per run. To reduce sampling variability, we run each question with five distinct random seeds. We aggregate all $22\times5=110$ runs by averaging each metric over seeds and then over questions.

\paragraph{Inference and scoring.}
For Qwen3.5, we use a 128,000-token context window, temperature 0.6, top-$p=0.95$, and top-$k=20$. Responses are limited to 8,192 tokens with tools and 16,384 without. Each response counts as one step and may include multiple calls. Once the budget runs out, the agent answers without tools. GPT-6.1 Sol~\citep{openai_gpt61sol} checks reference answer coverage and accepts semantically equivalent wording.

\section{Error Category Definitions}
\label{sec:appendix}
\label{app:error_categories}

We use the model's responses and the corresponding tool outputs to identify the main source of each error in Figure~\ref{fig:failure_counts}.

\paragraph{(A) Source identification.}
The model starts from the wrong paper, misidentifies the source of a figure in the question, or mistakes the main subject of the study for another entity.

\paragraph{(B) Evidence retrieval.}
The model fails to obtain a required passage, data point, figure, table, or supplementary file. This category also covers cases in which the model opens the correct document but never reaches the relevant location. We check the generated text against the tool outputs in context to determine whether the model obtained the key terms or values needed to answer the question.

\paragraph{(C) Linking and filtering.}
The model identifies the correct starting point but follows the wrong coauthor or citation, selects the wrong time period, comparison baseline, or figure panel, or overlooks a condition that determines which result applies.

\paragraph{(D) Evidence interpretation.}
The model accesses the relevant material but misunderstands a passage, misreads a table entry or figure legend, mistakes the direction of a trend, or inaccurately summarizes the evidence.

\paragraph{(E) Reasoning and calculation.}
The error arises when the model uses the available premises to compare results, explain a causal relationship, perform a calculation, or extrapolate beyond the observations.

\paragraph{(O) Other errors.}
This category covers invalid submissions, repeated action loops, truncated responses, interrupted runs, mismatched inputs, and conflicts in scoring.

\begin{table*}[!t]
    \centering
    \caption{Research tools available to PaperTrail through \texttt{run\_code(code)}. All arguments are required, nonempty strings. The output column describes what Python receives on a successful call.}
    \label{tab:research_tools}
    \small
    \setlength{\tabcolsep}{3.5pt}
    \renewcommand{\arraystretch}{1.11}
    \begin{tabular*}{\textwidth}{@{\extracolsep{\fill}}l>{\raggedright\arraybackslash}p{0.104\textwidth}
        >{\raggedright\arraybackslash}p{0.196\textwidth}
        >{\raggedright\arraybackslash}p{0.259\textwidth}
        >{\raggedright\arraybackslash}p{0.212\textwidth}@{}}
    \toprule
    \textbf{Name} & \textbf{Parameters} & \textbf{Input} & \textbf{Output} & \textbf{Description} \\
    \midrule
    \texttt{web\_search} & \texttt{query}
      & Search terms or a question
      & Ranked list of results with titles, links, and snippets
      & Find candidate papers and source links. \\
    \addlinespace[3pt]
    \texttt{visit\_webpage} & \texttt{web\_url}
      & Public webpage URL
      & Page content as a Markdown string
      & Read page text and identify links to papers. \\
    \addlinespace[3pt]
    \texttt{pdf\_extract} & \texttt{pdf\_url}
      & PDF URL, arXiv ID or link, or authorized local path
      & Dictionary of paper ID, text, figures, and tables
      & Extract text, captions, image paths, and table cells. \\
    \addlinespace[3pt]
    \texttt{text\_retriever} & \texttt{content}, \texttt{query}
      & Source text and a search query
      & Ranked passages with chunk IDs, character offsets, and scores
      & Locate relevant passages within the supplied text. \\
    \addlinespace[3pt]
    \texttt{load\_img} & \texttt{url}
      & Figure or table image path, or image URL
      & Dictionary with image URL, width, and height
      & Send the image to the model for visual inspection. \\
    \bottomrule
    \end{tabular*}
\end{table*}

\newpage
\section{Human Validation of EviTrace}
\label{app:human_validation}

Two PhD candidates (R1 and R2) assessed the generated answers and checked for shortcuts. For each outcome in Table~\ref{tab:human_validation}, $n_{ab}$ counts items with labels $a$ and $b$ from R1 and R2, respectively. For a sample of $n$ items, the raters' positive rates are $p_1=(n_{++}+n_{+-})/n$ and $p_2=(n_{++}+n_{-+})/n$. We compute observed agreement $P_o$, chance agreement $P_e$, and Cohen's $\kappa$ as
\begin{equation}
\label{eq:human_agreement}
\begin{array}{@{}r@{\;}c@{\;}l@{}}
P_o & = & \displaystyle\frac{n_{++}+n_{--}}{n},\\[6pt]
P_e & = & p_1p_2+(1-p_1)(1-p_2),\\[4pt]
\kappa & = & \displaystyle\frac{P_o-P_e}{1-P_e}\quad (P_e<1).
\end{array}
\end{equation}

\paragraph{Questions with a unique answer.}
The candidates gave the same answer on 97 of 100 questions. R1 matched the model on 99 questions and R2 on 97. Both matched on 97 questions and neither matched on one, yielding 98\% agreement on whether their answers matched the model ($\kappa=0.492$).

\paragraph{Open-ended questions.}
Both candidates accepted all 80 answers. Thus $P_o=P_e=1$, so the denominator of $\kappa$ is zero and $\kappa$ is undefined.

\paragraph{Evidence necessity.}
For 100 questions that passed the JNE check (Section~\ref{sec:task_construction}), the candidates tested whether they could omit a designated evidence unit and still answer the question. R1 flagged eight questions and R2 six. Both found shortcuts in five and ruled them out in 91, yielding 96\% agreement ($\kappa=0.693$).

\begin{table}[!ht]
    \centering
    \caption{Agreement between R1 and R2. The two signs give their labels in order, with $+$ indicating that the row condition holds.}
    \label{tab:human_validation}
    \small
    \setlength{\tabcolsep}{1.3pt}
    \renewcommand{\arraystretch}{1.14}
    \begin{tabular*}{\columnwidth}{@{\extracolsep{\fill}}lccccrrc@{}}
    \toprule
    \textbf{Outcome} & $++$ & $+-$ & $-+$ & $--$ & $P_o$ & $P_e$ & $\kappa$ \\
    \midrule
    Model match & 97 & 2 & 0 & 1 & 98\% & 96.06\% & 0.492 \\
    Acceptable & 80 & 0 & 0 & 0 & 100\% & 100\% & \textit{Undefined} \\
    Shortcut & 5 & 3 & 1 & 91 & 96\% & 86.96\% & 0.693 \\
    \bottomrule
    \end{tabular*}
\end{table}

\newpage
\section{Research Tools}
\label{app:research_tools}

PaperTrail uses the same five Python functions during training and evaluation (Table~\ref{tab:research_tools}). The model submits code through \texttt{run\_code} and can reuse variables across steps. Each model response counts as one step, even when the code calls several functions.

\paragraph{From text to visual evidence.}
In one EpiBench rollout, the agent found the MoCo paper with \texttt{web\_search} and parsed it with \texttt{pdf\_extract}. It used \texttt{text\_retriever} to locate a passage about the memory bank, then passed the image path for Figure~3 of that paper to \texttt{load\_img}. Python received the image metadata, and the model saw the figure in its next input.

\paragraph{Tool availability.}
The 10,493 SFT turns that allowed tool use contained 50,995 successful function calls. During evaluation, the agent can use tools on nonfinal EpiBench turns, PaperMind Q3 and Q4, and MM-BrowseComp. Only PaperMind Q3 and Q4 permit access to local PDFs. The agent answers without tools on all other turns and when its step budget runs out.

\end{document}